\documentclass[10pt,twocolumn,letterpaper]{article}

\usepackage[pagenumbers]{cvpr}

\definecolor{cvprblue}{rgb}{0.21,0.49,0.74}
\usepackage[pagebackref,breaklinks,colorlinks,allcolors=cvprblue]{hyperref}

\def\confName{CVPR}
\def\confYear{2027}
\title{Same Patient, Same Disease: One Anatomy-Aware Embedding for 2D–3D Brain MRI Retrieval}

\author{
\small Anxin Guo$^{1,*}$, Bohan Zhan$^{1,*}$, Yu Fang$^{1}$, Minhui Yu$^{2}$, Yixin Wang$^{2}$,\\
\small Joseph Dehoney$^{2}$, Mingjie Li$^{1}$, Kilian M. Pohl$^{2}$, Hesheng Wang$^{1}$\\[3pt]
\small $^{1}$~Shanghai Jiao Tong University (sjtu.edu.cn) \hspace{1em} $^{2}$~Stanford University (stanford.edu)\\[2pt]
}

\begin{document}
\maketitle
\begingroup\renewcommand{\thefootnote}{\fnsymbol{footnote}}\footnotetext[1]{These authors share first authorship.}\endgroup

\begin{abstract}
Retrieving relevant prior cases is a long-standing need in neuroimaging and increasingly the step that grounds retrieval-augmented medical AI in real patient data. For brain MRI, it serves two needs: finding earlier scans of the same patient, and finding other patients with a similar disease. These two notions of similarity diverge: brains that look nearly identical can carry different diagnoses. Both become harder when the query is a few 2D slices and the database holds 3D volumes, since the slices cover only a fraction of the anatomy, and features from 2D and 3D encoders are not directly comparable. We propose UniAnat, which uses brain anatomy as the common reference to map sparse 2D slices and complete 3D volumes into one embedding that serves both needs. Multi-scale spatial encoding preserves the spatial layout of the brain, which facilitates the alignment of slice and volume representations and distinguishes individuals. Anatomical Region Interaction (ARI) locates the same regions in both inputs and models their relationships, which carry disease-related signal. On the same embedding, Anatomy-Guided Clinical Similarity (AGCS) refines disease-relevant ranking using morphometric relationships, leaving identity matching unchanged.Extensive experiments on four brain MRI datasets, including ADNI, OASIS-3, NCANDA, and ABCD, demonstrate that UniAnat achieves state-of-the-art performance in both subject re-identification and disease-relevant retrieval across 2D-to-3D and 3D-to-3D settings, while exhibiting strong cross-dataset generalization.

\end{abstract}

\section{Introduction}
\label{sec:intro}

Retrieving relevant prior cases is a long-standing need in neuroimaging~\cite{Faria2015BrainCBIR,NietoDelAmor2026NeuroCBIR,Arai2021DiseaseOriented}.
This need has become increasingly critical as medical vision-language systems progressively ground their outputs in retrieved patient data~\cite{xia2025mmed,zhou2025learnable}: the output capabilities of such systems are fundamentally bounded by the quality of their retrievers. 
While capable retrievers already exist for 2D imaging modalities like chest radiographs~\cite{Akash2024CheXtriev, Zhang2025RadIR}, brain MRI retrieval remains less explored.
Existing brain MRI foundation models~\cite{Tak2026BrainIAC, mazher2026towards} are built primarily for classification and segmentation, and perform poorly when used as retrievers.
Even after adaptation, they match the correct patient in only about 30\% of queries in our 2D-to-3D setting.

\begin{figure}[t]
    \centering
    \includegraphics[width=\columnwidth]{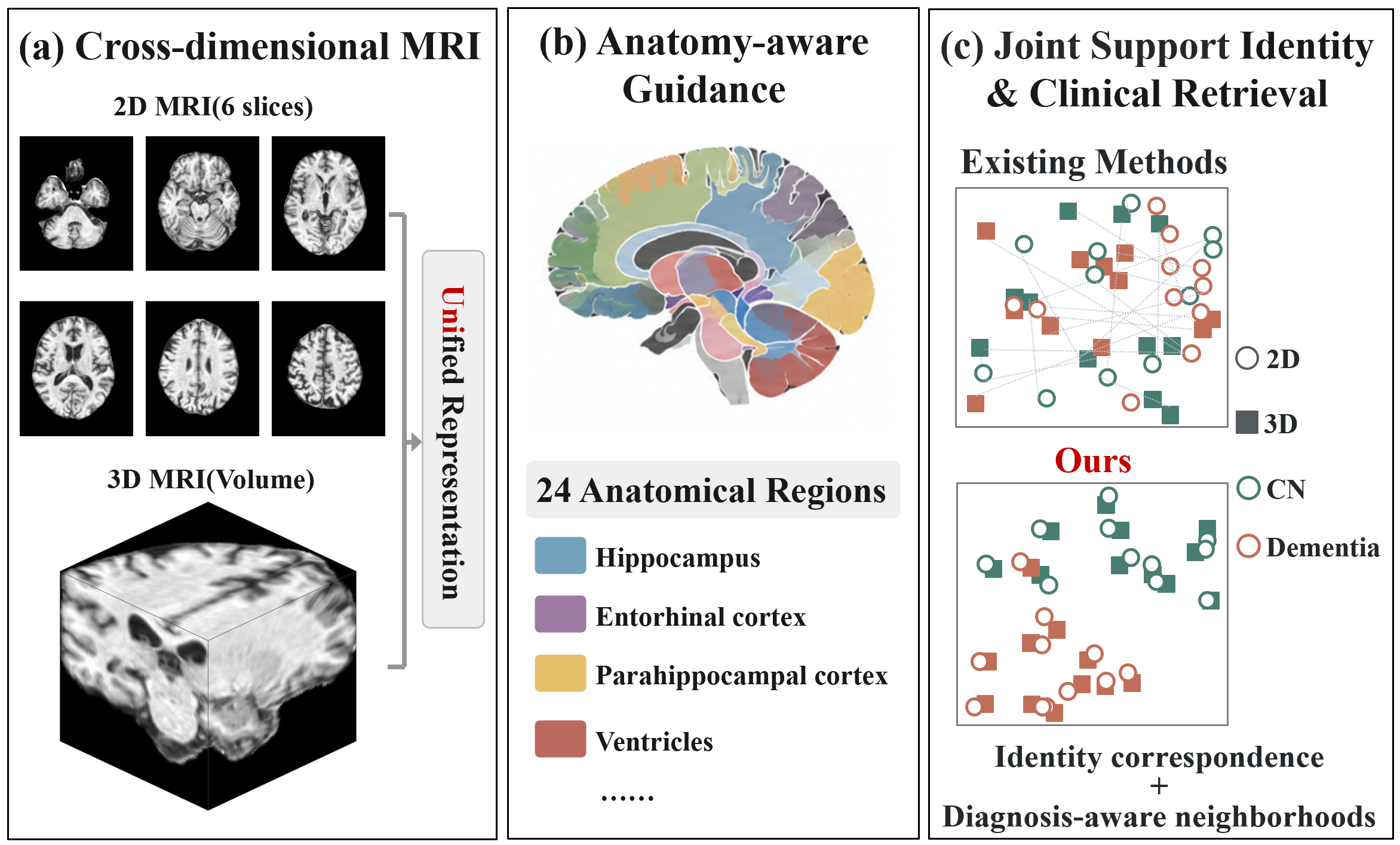}
    \caption{
    Motivation for unified brain MRI retrieval.
    (a) Cross-dimensional representation of 2D slices and 3D volumes.
    (b) Anatomy-aware guidance from 24 brain regions.
    (c) Joint preservation of patient identity and clinical similarity.
    }
    \label{fig:motivation}
    \vspace{-4mm}
\end{figure}

What counts as a relevant scan depends on the clinical purpose. 
For longitudinal follow-up, the relevant scans are earlier examinations of the same patient. 
For case-based assessment, they are scans of other patients with a similar clinical condition. 
These two notions of similarity often diverge. 
As shown in Fig.~\ref{fig:motivation}(c), the nearest neighbors of a scan in an identity-discriminative embedding frequently carry a different diagnosis: scans with nearly identical anatomy can reflect different clinical conditions, whereas anatomically distinct scans may share the same diagnosis.
Prior work targets only one objective at a time, focusing either on patient re-identification~\cite{Tian2025AllInOneMedReID,Puglisi2024DeepBrainPrint} or on disease-oriented retrieval ~\cite{Arai2021DiseaseOriented,tomoshige2025icbir}, leaving a retriever that serves both needs unexplored.

Both tasks become harder under realistic acquisition and application settings. Many clinical examinations provide only a few 2D slices~\cite{ellingson2015consensus,iglesias2023synthsr}, while reference databases contain complete 3D volumes. Some neuroimaging VQA systems also rely on a limited number of 2D MRI slices~\cite{peng2026omnibrainbench,hu2024omnimedvqa,bercea2026nova,wang2024enhancing}, further motivating 2D-to-3D retrieval.
Such queries present challenges in both anatomical coverage and feature representation: sparse 2D slices capture only part of the brain anatomy, while 2D and 3D encoders produce features that are not directly comparable. Aligning these representations through contrastive learning alone does not explicitly establish anatomical correspondence between the observed slices and complete volumes. Beyond this cross-dimensional challenge, existing brain MRI retrieval methods primarily focus on global brain morphology~\cite{Tian2025AllInOneMedReID}, while some incorporate anatomical information from specific regions~\cite{NietoDelAmor2026NeuroCBIR}. However, brain anatomy exhibits complex spatial organization, characterized by regional morphology and structural relationships among brain regions. Such anatomical characteristics remain insufficiently integrated into existing retrieval representations.

Our key observation is that brain anatomy offers a reference shared by both inputs. 
Although sparse 2D slices and complete 3D volumes differ in anatomical coverage, they share the same underlying anatomical organization, including the spatial arrangement and structural relationships among brain regions. The same anatomical organization also helps distinguish the two notions of similarity: the overall spatial layout and regional characteristics of the brain contribute to individual identity, whereas disease status is often associated with morphological changes in specific brain regions, such as hippocampal and entorhinal cortical atrophy and ventricular enlargement in neuro-degenerative disorders~\cite{frisoni2010clinical,Du2001Entorhinal,Kim2024CoexistingAtrophy}.
In short, anatomy tells us where to look to match a slice to a volume, and what to look at to distinguish subject identity from disease-related characteristics.

Based on this observation, we propose UniAnat, which maps sparse 2D slices and complete 3D volumes into one anatomy-aware embedding. Multi-scale spatial encoding preserves the spatial layout of the brain at several resolutions, which facilitates the alignment of slice and volume representations and distinguishes individuals. Anatomical Region Interaction (ARI) locates the same anatomical regions in both inputs, using a lightweight locator for 2D slices, and models their structural relationships, which carry disease-related signal. The resulting representations are jointly optimized through identity-preserving contrastive learning and diagnosis-aware ranking. On the same embedding, Anatomy-Guided Clinical Similarity (AGCS) refines the ranking for disease-relevant retrieval using morphometric relationships in disease-related regions, leaving the identity matching unchanged. 

We evaluate UniAnat on four brain MRI datasets, including ADNI~\cite{petersen2010alzheimer}, OASIS-3~\cite{lamontagne2019oasis}, NCANDA~\cite{brown2015ncanda}, and ABCD~\cite{casey2018abcd}, and compare it with representative brain MRI and general medical imaging models across 2D-to-3D and 3D-to-3D retrieval settings, assessing both subject identity and disease-related similarity. On ADNI, UniAnat achieves mS@1 scores of 92.03\% and 98.91\% for identity retrieval, and bNDCG@10 scores of 83.51\% and 85.01\% for disease-relevant retrieval in the two settings, respectively, demonstrating state-of-the-art (SOTA) performance across both retrieval objectives. Results on the remaining three datasets further support the effectiveness and generalizability of the unified anatomical representation across input formats and retrieval objectives.
Our main contributions are summarized as follows:
\begin{itemize}
    \item We propose UniAnat, a unified anatomy-aware framework supporting 2D-to-3D and 3D-to-3D brain MRI retrieval for both subject re-identification and disease-relevant retrieval.

    \item We combine multi-scale spatial encoding and anatomical region interaction (ARI) with joint identity and diagnosis optimization, and introduce Anatomy-Guided Clinical Similarity (AGCS) to refine disease-relevant ranking using regional morphometric relationships.

    \item Extensive experiments on four brain MRI datasets demonstrate UniAnat's effectiveness across input formats and retrieval objectives, and its cross-dataset generalizability.
\end{itemize}

\section{Related Work}
\label{sec:related_work}

\begin{figure*}[t]
    \centering
    \includegraphics[width=\textwidth]{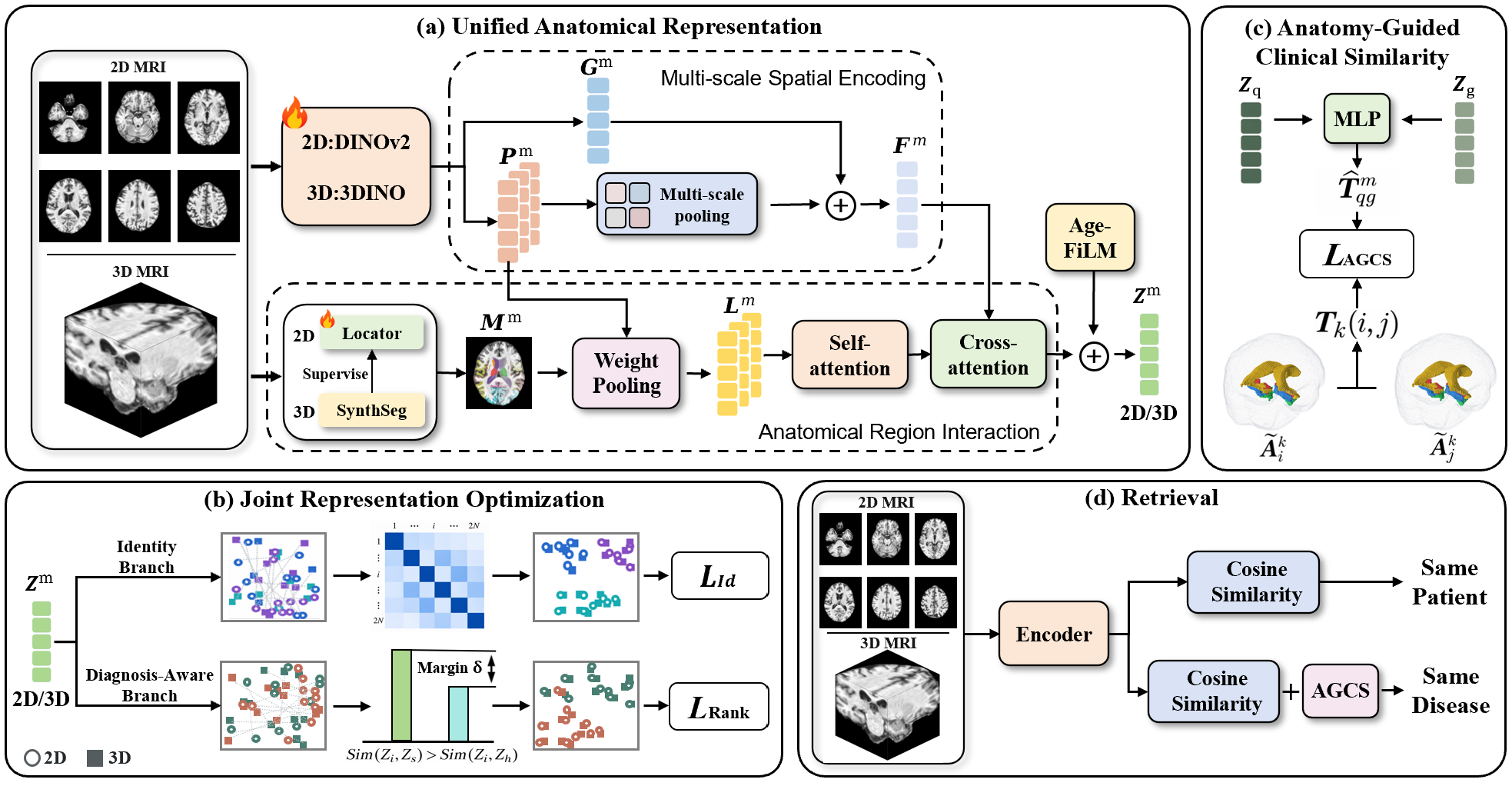}
    \vspace{-5mm}
    \caption{
    Overview of the proposed UniAnat framework.
    (a) We construct a Unified Anatomical Representation for 2D and 3D MRI through Multi-scale Spatial Encoding, Anatomical Region Interaction (ARI), and Age-FiLM.
    (b) We jointly optimize the representations through identity-preserving contrastive learning (top) and diagnosis-aware ranking (bottom). Circles and squares represent 2D and 3D embeddings in the shared space, respectively. Different colors represent different subject identities in the upper branch and different diagnostic categories in the lower branch.
    (c) Anatomy-Guided Clinical Similarity (AGCS) leverages disease-related morphometric relationships to refine similarity estimates between patients.
    (d) The learned embeddings support subject re-identification through cosine similarity and disease-relevant retrieval through AGCS-refined similarity.
    }
    \label{fig:method}
    \vspace{-4mm}
\end{figure*}

\subsection{Medical Image Retrieval}
\label{sec:rw_retrieval}
Medical image retrieval has been explored in 2D imaging, particularly chest radiographs. CheXtriev~\cite{Akash2024CheXtriev} incorporates anatomical region relationships for similar-case retrieval, while RadIR~\cite{Zhang2025RadIR} leverages report-derived supervision to model image-to-image similarity.
Brain MRI retrieval has progressed from neuroanatomical phenotype matching~\cite{Faria2015BrainCBIR} and morphology-based fingerprints~\cite{Wachinger2015BrainPrint} to contrastive representations~\cite{Puglisi2024DeepBrainPrint}. More recently, NeuroCBIR~\cite{NietoDelAmor2026NeuroCBIR} supports whole-brain and region-specific MRI retrieval, while MaMI~\cite{Tian2025AllInOneMedReID} explores medical image re-identification across modalities. Related studies such as UniMiSS~\cite{Xie2022UniMiSS} and UniMiSS+~\cite{Xie2024UniMiSSPlus} investigate unified 2D and 3D medical representations, and Brat~\cite{Kayser2026Brat} aligns multiple brain MRI views. Despite these advances, retrieval from sparse 2D queries against complete 3D brain MRI volumes remains less explored, particularly when considering both subject identity and disease-related similarity.

\subsection{Anatomy-aware Representation and Similarity Learning}
\label{sec:rw_anatomy}

Pretrained models such as DINOv2~\cite{Oquab2024DINOv2} and 3DINO~\cite{Xu2025ThreeDINO}, together with brain MRI foundation models including BrainIAC~\cite{Tak2026BrainIAC} and NeuroVFM~\cite{Kondepudi2026NeuroVFM}, provide transferable visual representations. Anatomy-aware learning further captures local spatial context~\cite{Wu2024VoCo}, anatomical part--whole relationships~\cite{Taher2024AdamV2}, and structural correspondences~\cite{Mok2024ModalityAgnostic}. Graph-of-Differences incorporates anatomy-structured differences for medical image re-identification~\cite{Wasalathilaka2026GraphDifferences}. While these studies demonstrate the value of anatomical information in representation learning, capturing both global brain organization and localized structural variations remains challenging. Furthermore, disease-relevant retrieval requires sensitivity to regional morphometric relationships associated with neurodegenerative disorders~\cite{frisoni2010clinical}, which may not be adequately reflected by overall embedding similarity. UniAnat addresses these challenges through anatomy-aware representation learning and disease-relevant similarity modeling.

\section{Method}
\label{sec:method}

\subsection{Overview}
\label{sec:method_overview}

Given sparse 2D slices or a complete 3D MRI volume as a query, our objective is to retrieve relevant scans from a gallery of 3D brain MRI volumes. As illustrated in Fig.~\ref{fig:method}, UniAnat employs separate encoding pathways for 2D and 3D inputs, with Multi-scale Spatial Encoding capturing anatomical structures at multiple resolutions and Anatomical Region Interaction (ARI) modeling regional features and their structural relationships based on a shared anatomical organization. The representation network is jointly optimized with identity-preserving contrastive learning and diagnosis-aware ranking, producing comparable 2D and 3D embeddings that capture both subject-specific and disease-related information. Finally, Anatomy-Guided Clinical Similarity (AGCS) incorporates morphometric relationships between patients to refine disease-relevant retrieval rankings, while preserving the original cosine similarity for subject re-identification.
Further methodological details, including model architecture and training procedures, are provided in the supplementary material.

\subsection{Unified Anatomical Representation}
\label{sec:method_multiscale}
To construct a unified anatomical representation for sparse 2D slices and complete 3D MRI volumes, we leverage their shared anatomical organization and integrate multi-scale spatial encoding with anatomical region interaction to capture brain spatial structures, regional anatomical features, and their relationships. Age-conditioned feature modulation further refines the anatomical representation, yielding a unified MRI embedding for retrieval.

\noindent\textbf{Multi-scale Spatial Encoding.}
To characterize the spatial organization of the brain across different input formats and improve the comparability of 2D and 3D MRI representations, we integrate global and multi-scale spatial features through multi-scale spatial encoding.
Given an MRI input $I^m$, where $m \in \{\mathrm{2D}, \mathrm{3D}\}$ denotes the input format, we first extract the global CLS feature $G^m$ and patch features $P^m$ using a visual encoder:
\begin{equation}
    (G^m, P^m) = \operatorname{VisualEncoder}(I^m).
\end{equation}

We then apply adaptive average pooling to the patch features at multiple resolutions. The resulting features are concatenated to form the multi-scale spatial feature $S^m$:
\begin{equation}
\begin{aligned}
    P_l^m &= \operatorname{AvgPool}_l(P^m),\\
    S^m &= \operatorname{Concat}\left(
        \{P_l^m\}_{l \in \mathcal{S}_m}
    \right),
\end{aligned}
\end{equation}
where $\mathcal{S}_m$ denotes the set of pooling scales for each input format. Finally, the global and multi-scale spatial features are projected into a common feature dimension and fused to obtain an initial anatomical representation:
\begin{equation}
    F^m = \operatorname{Norm}\left(
        \phi_g^m(G^m) + \phi_s^m(S^m)
    \right),
\end{equation}
where $\phi_g^m$ and $\phi_s^m$ denote learnable projection layers for the global and multi-scale spatial features, respectively, and $\operatorname{Norm}$ denotes $\ell_2$ normalization.

\noindent\textbf{Anatomical Region Interaction.}
To further leverage the anatomical information shared across 2D and 3D MRI and model structural relationships among brain regions and between regional and global representations, we introduce Anatomical Region Interaction (ARI).
Specifically, for 3D inputs, we obtain anatomical segmentation masks using SynthSeg~\cite{Billot2023SynthSeg} and group the anatomical labels into 24 regions. Since volumetric segmentation is not directly available from sparse 2D slices, we train a lightweight anatomical locator with SynthSeg annotations to predict the corresponding regional masks. Local anatomical features are then extracted through mask-guided weighted pooling of the patch features:
\begin{equation}
    L_r^m = \operatorname{WeightedPool}(P^m, M_r^m),
    \qquad r=1,\ldots,24,
\end{equation}
where $M_r^m$ denotes the anatomical mask of the $r$-th region, and $L_r^m$ represents its local anatomical feature. To model structural relationships among brain regions, we apply self-attention to the local feature sequence $L^m=[L_1^m,\ldots,L_{24}^m]$, allowing each region to incorporate information from other regions:
\begin{equation}
    \widetilde{L}^m = \operatorname{SelfAttn}(L^m).
\end{equation}

Building on the regional interactions, we employ global-to-local cross-attention to selectively integrate local anatomical information into the multi-scale representation. Specifically, the multi-scale representation $F^m$ serves as the query, while the updated local features $\widetilde{L}^m$ serve as the keys and values. The resulting information is incorporated through a residual connection:
\begin{equation}
    \widetilde{F}^m =
    F^m + \lambda^m \odot
    \operatorname{CrossAttn}
    \left(F^m, \widetilde{L}^m, \widetilde{L}^m\right),
\end{equation}
where $\lambda^m$ denotes a learnable channel-wise residual scaling parameter, and $\widetilde{F}^m$ represents the corresponding enhanced anatomical representation.

\noindent\textbf{Age-conditioned Feature Modulation.}
As age-related morphological changes may affect brain MRI features, we incorporate age-conditioned feature modulation to account for anatomical variations across different ages. Specifically, the scan age $a$ is normalized using the training-set mean $\mu_a$ and age range $R_a$, and then passed through an MLP to generate channel-wise scaling and shifting parameters $\gamma$ and $\beta$:
\begin{equation}
\begin{aligned}
    \hat{a} &= \frac{a-\mu_a}{R_a},\\
    (\gamma,\beta) &= \operatorname{MLP}_{\mathrm{age}}(\hat{a}).
\end{aligned}
\end{equation}
The resulting parameters are applied to the anatomical representation $\widetilde{F}^m$ through feature-wise linear modulation (FiLM)~\cite{Perez2018FiLM}, followed by $\ell_2$ normalization to obtain the final MRI embedding:
\begin{equation}
    Z^m = \operatorname{Norm}\left(
    (1+\gamma)\odot\widetilde{F}^m+\beta
    \right),
\end{equation}
where $\odot$ denotes element-wise multiplication. The modulation module is shared across the 2D and 3D pathways.

\subsection{Joint Representation Optimization}
\label{sec:method_learning}
For a unified embedding that supports both subject re-identification and disease-relevant retrieval, we jointly employ identity-preserving contrastive learning and diagnosis-aware ranking.

We apply multi-positive supervised contrastive learning (SupCon)~\cite{Khosla2020SupCon} to the combined 2D and 3D embeddings, preserving subject identity across examinations and input formats. For each anchor, all other samples from the same subject, including paired 2D/3D observations and longitudinal examinations, are treated as positives, while samples from different subjects serve as negatives. The identity contrastive loss is defined as:
\begin{equation}
\mathcal{L}_{\mathrm{id}}
=
-\frac{1}{2N}\sum_{i=1}^{2N}
\frac{1}{|\mathcal{P}(i)|}
\sum_{p\in\mathcal{P}(i)}
\log
\frac{
\exp(Z_i^\top Z_p/\tau_{\mathrm{id}})
}{
\sum_{j\neq i}^{2N}
\exp(Z_i^\top Z_j/\tau_{\mathrm{id}})
},
\end{equation}
where $N$ denotes the number of MRI examinations in each training batch, yielding $2N$ embeddings from paired 2D and 3D inputs. $Z_i$ represents the $i$-th normalized embedding in the combined batch, covering both input formats. $\mathcal{P}(i)$ denotes the set of same-subject positives, and $\tau_{\mathrm{id}}$ is the temperature parameter.

While contrastive learning preserves subject-specific information, diagnosis-aware ranking introduces disease-related similarity constraints between different patients within the same embedding space. For each examination $i$, we select two sets of 3D candidates from other subjects: $\mathcal{S}_i$ with matching diagnoses and $\mathcal{H}_i$ with different diagnoses. The corresponding 2D and 3D embeddings serve as separate anchors against the same candidate sets. We first compute the relative similarity difference:
\begin{equation}
    \Delta_i^m(s,h)
    = (Z_i^m)^\top
    (Z_s^{\mathrm{3D}}-Z_h^{\mathrm{3D}}).
\end{equation}
The diagnosis-aware ranking loss encourages the similarity to
same-diagnosis candidates to exceed that of different-diagnosis candidates by a margin. We average the loss over all candidate pairs for each anchor and across the 2D-to-3D and 3D-to-3D retrieval directions:
\begin{equation}
    \ell_i^m
    = \frac{1}{|\mathcal{S}_i||\mathcal{H}_i|}
    \sum_{\substack{s\in\mathcal{S}_i\\h\in\mathcal{H}_i}}
    \operatorname{softplus}\left(
    \frac{\delta-\Delta_i^m(s,h)}
    {\tau_{\mathrm{rank}}}
    \right),
\end{equation}
\begin{equation}
    \mathcal{L}_{\mathrm{rank}}
    = \frac{1}{2|\mathcal{V}|}
    \sum_{i\in\mathcal{V}}
    \left(\ell_i^{\mathrm{2D}}+\ell_i^{\mathrm{3D}}\right),
\end{equation}
where $m\in\{\mathrm{2D},\mathrm{3D}\}$ denotes the input format, $\delta$ is the ranking margin, $\tau_{\mathrm{rank}}$ is the temperature parameter, and $\mathcal{V}$ denotes the set of examinations with valid ranking candidates available.

Additionally, the 2D anatomical locator is supervised using SynthSeg-generated patch-level anatomical labels through a class-weighted cross-entropy loss $\mathcal{L}_{\mathrm{loc}}$. The overall objective for joint representation optimization is:
\begin{equation}
\mathcal{L}_{\mathrm{total}}
=
\mathcal{L}_{\mathrm{id}}
+
\mathcal{L}_{\mathrm{rank}}
+
\mathcal{L}_{\mathrm{loc}}.
\end{equation}

\subsection{Anatomy-Guided Clinical Similarity}
\label{sec:method_agcs}
Although joint representation optimization incorporates both identity and diagnosis supervision, overall embedding similarity may not fully reflect morphological differences in disease-related brain regions. To address this, we introduce Anatomy-Guided Clinical Similarity (AGCS), which leverages regional morphometric relationships to refine disease-relevant retrieval similarity while preserving the original similarity for subject re-identification.

Specifically, we extract morphometric features from four disease-related anatomical groups using SynthSeg segmentations: the hippocampus, entorhinal cortex, parahippocampal cortex, and ventricles~\cite{menze2026brain,planche2022structural}. These features include bilateral volume measurements normalized by intracranial volume and hippocampal asymmetry, followed by standardization using training-set statistics. We then construct continuous anatomical similarity targets based on pairwise morphometric distances:
\begin{equation}
    T_k(i,j) =
    \exp\left(
    -\frac{\|\widetilde{A}_i^k-\widetilde{A}_j^k\|_2^2}
    {2\rho_k^2}
    \right),
\end{equation}
where $\widetilde{A}_i^k$ denotes the standardized morphometric features of patient $i$ for anatomical group $k\in\{1,\ldots,4\}$, and $\rho_k$ is a region-specific distance scale estimated from the training set.
Given a query scan $q$ and a 3D gallery scan $g$, we construct a symmetric pairwise feature from their anatomical embeddings $Z_q^m$ and $Z_g^{\mathrm{3D}}$, and employ an MLP to predict anatomical similarities across the four groups:
\begin{equation}
\begin{aligned}
    D_{qg}^m
    &= [|Z_q^m-Z_g^{\mathrm{3D}}|;
    Z_q^m\odot Z_g^{\mathrm{3D}}],\\
    \widehat{T}_{qg}^m
    &= \operatorname{sigmoid}
    \left(\operatorname{MLP}(D_{qg}^m)\right).
\end{aligned}
\end{equation}

The predicted regional similarities are then aggregated to refine the original cosine similarity for disease-relevant retrieval:
\begin{equation}
    S_{\mathrm{clin}}^m(q,g)
    = (Z_q^m)^\top Z_g^{\mathrm{3D}}
    + \eta\sum_{k=1}^{4}
    \omega_k
    \left(2\widehat{T}_k^m(q,g)-1\right),
\end{equation}
where $\omega_k$ denotes the learned softmax-normalized weight for anatomical group $k$, and $\eta$ controls the magnitude of the similarity correction.

During training, the MRI representation network is frozen, and AGCS is optimized with LambdaRank~\cite{Burges2006LambdaRank} for disease-relevant ranking and a SmoothL1 loss for anatomical similarity supervision:
\begin{equation}
    \mathcal{L}_{\mathrm{AGCS}}
    = \mathcal{L}_{\mathrm{LambdaRank}}
    + \frac{\mu}{4}
    \sum_{k=1}^{4}
    \mathcal{L}_{\mathrm{anat}}^k,
\end{equation}
where $\mathcal{L}_{\mathrm{anat}}^k$ measures the regression error over valid cross-patient pairs, and $\mu$ balances the two objectives. At inference, subject re-identification retains the original cosine similarity, while disease-relevant retrieval employs the AGCS-refined similarity. AGCS operates solely on the learned embeddings, requiring no additional segmentation or morphometric measurements during similarity scoring.

\section{Experiments}
\begin{table*}[t]
\centering
\caption{Comparison of identity retrieval and binary clinical similarity retrieval
on ADNI and OASIS-3. All values are percentages (\%). The best and second-best
results in each dataset/metric are shown in \textbf{bold} and
\underline{underlined}, respectively.}
\label{tab:main_results}
\vspace{-1mm}
\footnotesize
\setlength{\tabcolsep}{3pt}
\renewcommand{\arraystretch}{1}

\begin{tabular*}{\textwidth}{@{\extracolsep{\fill}}ll*{10}{c}@{}}
\toprule

\textbf{Dataset} & \textbf{Method}
& \multicolumn{4}{c}{\textbf{Identity Retrieval}}
& \multicolumn{6}{c}{\textbf{Clinical Retrieval}} \\

\cmidrule(lr){3-6}
\cmidrule(lr){7-12}

& & \multicolumn{2}{c}{mS@1}
& \multicolumn{2}{c}{mS@5}
& \multicolumn{2}{c}{bNDCG@10}
& \multicolumn{2}{c}{Top10 BAcc}
& \multicolumn{2}{c}{mP@10} \\

\cmidrule(lr){3-4}
\cmidrule(lr){5-6}
\cmidrule(lr){7-8}
\cmidrule(lr){9-10}
\cmidrule(lr){11-12}

& & 2D & 3D
& 2D & 3D
& 2D & 3D
& 2D & 3D
& 2D & 3D \\

\midrule


ADNI & BrainIAC~\cite{Tak2026BrainIAC}
& 5.44 & 47.46
& 15.58 & 60.51
& 63.35 & 62.15
& 69.60 & 63.98
& 62.88 & 61.68 \\

& MARS~\cite{qiu2026large}
& 6.52 & 73.55
& 15.58 & 85.87
& 63.56 & 63.90
& 69.10 & 65.06
& 63.54 & 63.41 \\

& NeuroCBIR~\cite{NietoDelAmor2026NeuroCBIR}
& 14.86 & 64.49
& 37.32 & 71.74
& \underline{76.24} & \underline{71.84}
& \underline{76.74} & 71.33
& \underline{76.16} & \underline{72.25} \\

& NeuroVFM~\cite{Kondepudi2026NeuroVFM}
& 31.88 & 87.32
& 52.90 & \underline{93.48}
& 66.02 & 67.19
& 67.15 & \underline{72.34}
& 64.59 & 67.33 \\

& MaMI~\cite{Tian2025AllInOneMedReID}
& \underline{69.93} & \underline{89.49}
& \underline{84.06} & 92.03
& 63.78 & 62.99
& 69.32 & 63.61
& 63.68 & 62.16 \\

\cmidrule(lr){2-12}

& \textbf{Ours}
& \textbf{92.03} & \textbf{98.91}
& \textbf{97.10} & \textbf{99.28}
& \textbf{83.51} & \textbf{85.01}
& \textbf{85.18} & \textbf{84.83}
& \textbf{83.49} & \textbf{85.10} \\

\midrule


OASIS-3 & BrainIAC~\cite{Tak2026BrainIAC}
& 3.66 & 53.15
& 8.35 & 61.79
& 59.67 & 58.54
& 56.66 & 53.83
& 59.08 & 58.34 \\

& MARS~\cite{qiu2026large}
& 1.90 & 46.85
& 6.00 & 59.74
& 57.01 & 60.23
& 53.01 & 58.76
& 57.00 & 59.53 \\

& NeuroCBIR~\cite{NietoDelAmor2026NeuroCBIR}
& 7.61 & \underline{61.35}
& 17.28 & 67.50
& 59.83 & 61.59
& 56.82 & 59.23
& 59.51 & 61.58 \\

& NeuroVFM~\cite{Kondepudi2026NeuroVFM}
& 9.66 & 59.44
& 21.82 & \underline{69.99}
& 60.12 & \underline{62.39}
& 56.93 & \underline{60.70}
& 59.65 & \underline{62.15} \\

& MaMI~\cite{Tian2025AllInOneMedReID}
& \underline{58.86} & 58.42
& \underline{68.67} & 67.94
& \underline{60.26} & 59.81
& \underline{58.40} & 60.39
& \underline{60.20} & 59.94 \\

\cmidrule(lr){2-12}

& \textbf{Ours}
& \textbf{70.28} & \textbf{83.31}
& \textbf{80.82} & \textbf{87.70}
& \textbf{69.89} & \textbf{69.37}
& \textbf{71.36} & \textbf{69.55}
& \textbf{69.82} & \textbf{69.41} \\

\bottomrule
\end{tabular*}

\vspace{-3mm}

\end{table*}

\subsection{Datasets and Metrics}  
\noindent\textbf{ADNI.}
We conduct our experiments on T1-weighted brain MRI scans from ADNI. We construct a quality-controlled cohort of 2251 subjects with three diagnostic categories: cognitively normal (CN), mild cognitive impairment (MCI), and dementia. Subjects are divided into disjoint training, validation, and test sets of 1690, 215, and 346 subjects. Each subject contributes one baseline scan for clinical retrieval, while longitudinal scans are retained for identity retrieval, yielding 13,836 eligible scans. 

\noindent
\textbf{OASIS-3.} We further evaluate generalization on the independent OASIS-3 dataset with 787 clinically labeled subjects (625 CN, 22 MCI, and 140 dementia). Identity and clinical retrieval follow the same evaluation protocol as on ADNI. OASIS-3 is excluded from task-specific training and model selection.

\noindent\textbf{ABCD and NCANDA.}
We further investigate cross-age transferability using two adolescent brain MRI datasets: ABCD ~\cite{casey2018abcd} and NCANDA~\cite{brown2015ncanda}. ABCD contains 20455 T1-weighted MRI scans from 10787 subjects, while NCANDA includes 4855 scans from 785 subjects. Both datasets are divided at the family level into disjoint training, validation, and test sets, containing 8102/1078/1607 subjects for ABCD and 592/77/116 subjects for NCANDA.

\noindent\textbf{Evaluation Metrics.}
We evaluate identity retrieval using multi-scan subject retrieval accuracy at mS@1 and mS@5, which measures whether a scan of the same subject from a different day appears among the top-$K$ retrieved candidates. Scans from the same examination as the query are excluded from the gallery, ensuring that only scans acquired on different days are considered valid identity matches. For clinical similarity retrieval, we report bNDCG@10, Top10 BAcc, and mP@10. These metrics assess diagnosis-consistent ranking, retrieval-based diagnosis prediction, and the proportion of clinically relevant neighbors, respectively. Clinical metrics are macro-averaged across diagnosis categories for class balance. We further evaluate anatomical localization using mean absolute error (MAE) between predicted and reference regional occupancies and Top-1 accuracy of the dominant anatomical region on dominant patches. More details are provided in the supplementary material.

\subsection{Implementation Details.}
We used pretrained DINOv2 ViT-B/14~\cite{Oquab2024DINOv2} and 3DINO ViT-L~\cite{Xu2025ThreeDINO} as the 2D and 3D backbones, with LoRA ranks of 8 and 32, respectively. Training was performed on two NVIDIA RTX PRO 5000 GPUs. Global, multi-scale spatial, and anatomical features were integrated into a shared 256-dimensional embedding space. The representation model was trained for 15 epochs with equally weighted identity contrastive, diagnosis-aware ranking, and localization losses. We used the AdamW optimizer with a weight decay of 0.01, an effective batch size of 256, and learning rates ranging from $5\times10^{-5}$ to $3\times10^{-4}$. After freezing the representation model, we trained AGCS for 80 epochs using LambdaRank and anatomical similarity regression, with AdamW and a learning rate of $10^{-3}$. Checkpoints for both training stages were selected based on bNDCG@10. Additional experimental setup and implementation details are provided in the supplementary material.

\subsection{Results}
\noindent\textbf{Quantitative Comparison.}
Table~\ref{tab:main_results} compares our method with five representative approaches, including NeuroCBIR~\cite{NietoDelAmor2026NeuroCBIR}, a brain MRI retrieval framework; MaMI~\cite{Tian2025AllInOneMedReID}, a medical image re-identification method; BrainIAC~\cite{Tak2026BrainIAC} and NeuroVFM~\cite{Kondepudi2026NeuroVFM}, two neuroimaging foundation models; and MARS~\cite{qiu2026large}, a general-purpose MRI foundation model. For a consistent comparison, all baselines are adapted to our retrieval setting and optimized using the same identity-preserving contrastive learning and diagnosis-aware ranking objectives on ADNI. Each method incorporates architecture-specific adaptations while retaining its original feature extraction backbone. All methods employ 256-dimensional retrieval embeddings, with checkpoints selected based on ADNI validation performance. For 2D queries, MaMI employs a six-slice representation with a matched six-slice gallery, whereas the other methods align 2D queries with complete 3D MRI representations. 

On ADNI, our method achieves 92.03\% and 98.91\% mS@1 for 2D-to-3D and 3D-to-3D identity retrieval, outperforming the strongest baseline, MaMI, by 22.10 and 9.42 percentage points, respectively. For clinical retrieval, our method achieves bNDCG@10 scores of 83.51\% and 85.01\%, exceeding the best competing results from NeuroCBIR by 7.27 and 13.17 percentage points. These improvements under shared supervision highlight the effectiveness of our unified representation architecture in jointly preserving subject identity and capturing disease-relevant anatomical information. Moreover, the differing rankings of baseline methods across identity and clinical retrieval indicate that strong identity discrimination does not necessarily translate into clinically meaningful similarity.

On the independent OASIS-3 test set, our method maintains the best identity retrieval performance, achieving mS@1 scores of 70.28\% and 83.31\% for 2D-to-3D and 3D-to-3D retrieval, surpassing the strongest baselines by 11.42 and 21.96 percentage points, respectively. It also achieves the highest clinical bNDCG@10 scores of 69.89\% and 69.37\%, with improvements of 9.63 and 6.98 percentage points. These results further demonstrate the effectiveness of our architecture in learning unified cross-dimensional representations that support both patient matching and clinically relevant retrieval across datasets.

\begin{figure}[t]
    \centering
    \includegraphics[width=\columnwidth]{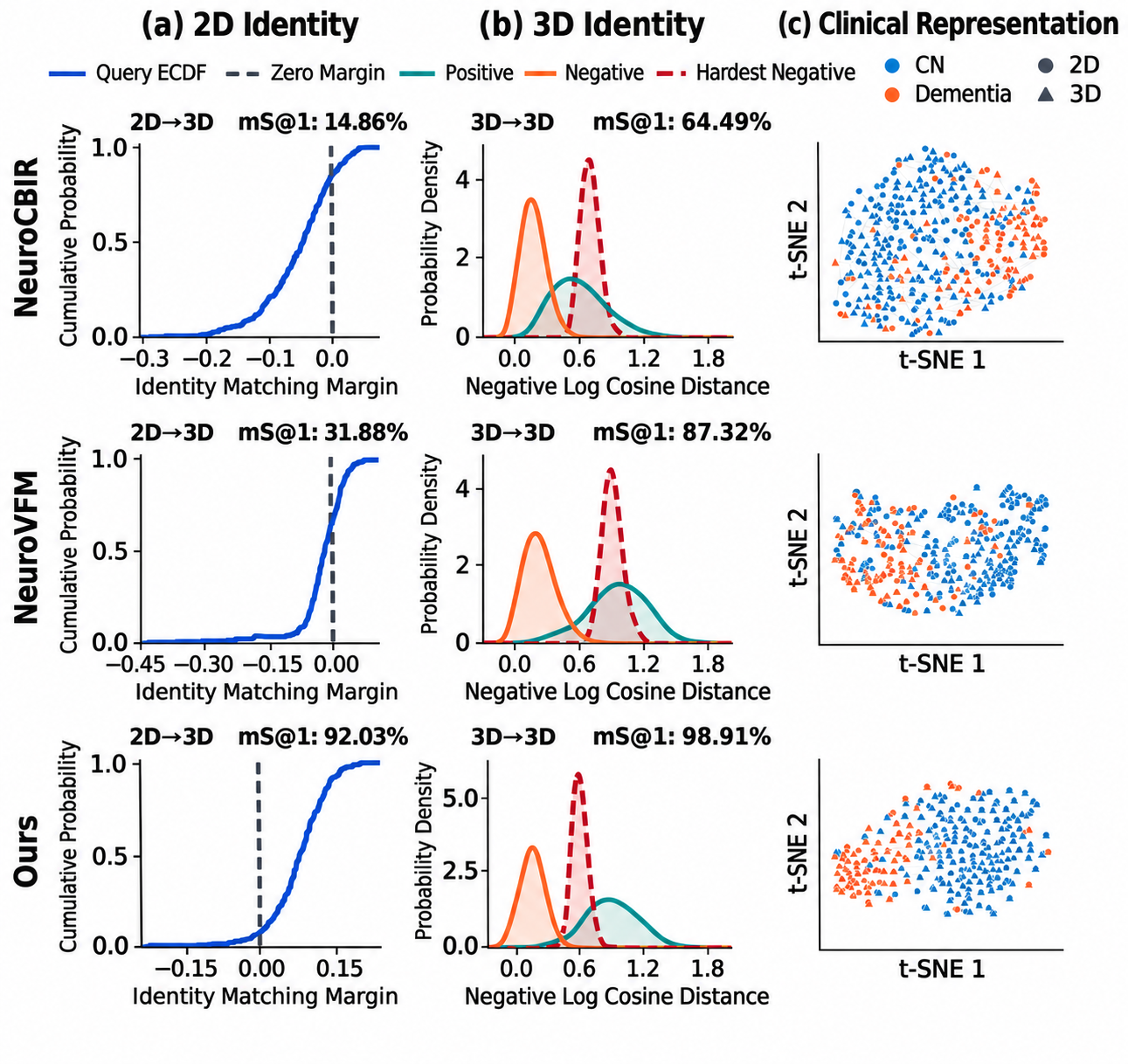}
    \vspace{-8mm}
    \caption{
    Analysis of identity discrimination and disease-related representations on ADNI.
    (a) Empirical cumulative distribution functions of 2D-to-3D identity matching margins.
    (b) Distributions of positive, negative, and hardest-negative similarities for 3D-to-3D retrieval.
    (c) Joint t-SNE projections of 2D and 3D embeddings.
    }
    \label{fig:qualitative_comparison}
    \vspace{-5mm}
\end{figure}

\noindent\textbf{Representation Analysis.}
To further investigate the learned MRI representations, we examine identity discrimination across both retrieval settings and disease-related feature organization on ADNI.

For 2D-to-3D identity retrieval, we examine the empirical cumulative distribution functions of identity matching margins, defined as the difference between the highest same-subject and different-subject similarities. Negative margins indicate incorrect Top-1 identity matches. As shown in Fig.~\ref{fig:qualitative_comparison}(a), NeuroCBIR and NeuroVFM exhibit negative margins for 85.14\% and 68.12\% of queries, respectively, whereas UniAnat reduces this proportion to 7.97\%, indicating reliable cross-dimensional identity matching.

For 3D-to-3D identity retrieval, we analyze the similarity distributions of positive, negative, and hardest-negative pairs using the negative logarithm of cosine distance, $-\log_{10}(1-\cos)$. As illustrated in Fig.~\ref{fig:qualitative_comparison}(b), UniAnat exhibits clearer separation between positive pairs and hardest negatives, with positive similarities concentrated at higher values. This observation is consistent with its identity mS@1 of 98.91\%.

Finally, the joint t-SNE visualizations in Fig.~\ref{fig:qualitative_comparison}(c) illustrate the organization of 2D and 3D embeddings across CN and dementia cases. Compared with the baselines, UniAnat exhibits more discernible disease-related grouping while achieving closer alignment between paired 2D and 3D representations of the same subject. These observations further illustrate the ability of our unified representation to capture both subject-specific and disease-related characteristics.

\begin{table}[t]
    \centering
    \caption{Cross-age identity retrieval performance on ABCD and
    NCANDA after target-dataset fine-tuning.
    Results are reported in percentages (\%).}
    \label{tab:cross_age}
    \vspace{-2mm}
    \small
    \setlength{\tabcolsep}{5pt}
    \renewcommand{\arraystretch}{0.8}
    \begin{tabular}{lcccc}
        \toprule
        & \multicolumn{2}{c}{\textbf{2D Identity}}
        & \multicolumn{2}{c}{\textbf{3D Identity}} \\
        \cmidrule(lr){2-3}
        \cmidrule(lr){4-5}
        \textbf{Dataset}
        & mS@1 & mS@5
        & mS@1 & mS@5 \\
        \midrule
        ABCD   & 98.73 & 99.55 & 96.10 & 97.19 \\
        NCANDA & 87.27 & 94.55 & 98.18 & 98.18 \\
        \bottomrule
    \end{tabular}
    \vspace{-4mm}
\end{table}

\noindent\textbf{Cross-Age Transferability.}
To investigate the transferability of UniAnat across age groups, we consider two brain MRI datasets with younger populations, NCANDA and ABCD. Starting from the ADNI-trained
model, we fine-tune UniAnat on each target dataset using sex labels as auxiliary supervision. Since their clinical annotations are not directly comparable to the diagnostic categories in ADNI, we focus on subject re-identification.

As shown in Table~\ref{tab:cross_age}, UniAnat achieves 2D-to-3D and 3D-to-3D mS@1 scores of 87.27\% and 98.18\% on NCANDA, respectively. On ABCD, the corresponding scores
reach 98.73\% and 96.10\%. These results demonstrate that the learned anatomical representations can be effectively adapted to younger populations while maintaining strong cross-dimensional identity retrieval performance.

\subsection{Ablation Study}
\label{sec:ablation}

We conduct ablation studies on ADNI to evaluate the contributions of Multi-scale Spatial Encoding, ARI, and AGCS to identity and disease-relevant retrieval. Results are reported in Table~\ref{tab:ablation}. Additional ablations of Age-FiLM, identity-preserving contrastive learning, and diagnosis-aware ranking are provided in the supplementary material.

\noindent\textbf{Effects of Multi-scale Spatial Encoding and ARI.}
The two components exhibit distinct strengths across retrieval objectives. Multi-scale Spatial Encoding substantially improves 2D-to-3D identity mS@1 from 50.00\% to 92.75\%, highlighting the importance of spatial organization for cross-dimensional identity matching. In contrast, ARI increases disease-relevant bNDCG@10 from 74.78\% to 83.30\%, demonstrating the benefit of modeling regional anatomical features and their structural relationships.

\noindent\textbf{Complementarity of Spatial and Anatomical Features.}
Combining Multi-scale Spatial Encoding and ARI maintains strong identity discrimination while improving disease-relevant retrieval. Compared with Multi-scale Spatial Encoding alone, the combined representation achieves higher bNDCG@10 scores in both retrieval settings. These results highlight the complementary roles of global spatial organization and anatomical region interactions in the unified representation.

\noindent\textbf{Effectiveness of AGCS.}
Building upon the combined representation, AGCS further improves disease-relevant bNDCG@10 to 83.51\% and 85.01\% for 2D-to-3D and 3D-to-3D retrieval, respectively, while preserving identity retrieval performance. This improvement demonstrates the benefit of incorporating disease-related morphometric relationships to refine clinical similarity without modifying the shared embeddings.

\begin{table}[t]
\centering
\caption{
Ablation study on ADNI.
Spa. denotes multi-scale spatial encoding.
}
\label{tab:ablation}

\footnotesize
\setlength{\tabcolsep}{2pt}
\renewcommand{\arraystretch}{0.95}
\vspace{-2mm}
\begin{tabular}{lcccccccc}
\toprule
\textbf{Method}
& \multicolumn{4}{c}{\textbf{Identity Retrieval}}
& \multicolumn{4}{c}{\textbf{Clinical Retrieval}} \\
\cmidrule(lr){2-5}
\cmidrule(lr){6-9}

& \multicolumn{2}{c}{mS@1 $\uparrow$}
& \multicolumn{2}{c}{mS@5 $\uparrow$}
& \multicolumn{2}{c}{bNDCG@10 $\uparrow$}
& \multicolumn{2}{c}{Top10 BAcc $\uparrow$} \\

& 2D & 3D
& 2D & 3D
& 2D & 3D
& 2D & 3D \\
\midrule

Baseline
& 50.00 & 95.65
& 71.38 & 97.83
& 74.78 & 76.76
& 79.49 & 80.80 \\

+ Spa.
& 92.75 & 98.91
& 95.65 & 99.64
& 76.49 & 79.93
& 75.97 & 80.87 \\

+ ARI
& 62.32 & 96.01
& 82.61 & 97.46
& 83.30 & 80.19
& 85.17 & 80.80 \\

+ Spa. + ARI
& 92.03 & 98.91
& 97.10 & 99.28
& 82.86 & 83.50
& 84.39 & 83.61 \\

\midrule
Full (Ours)
& 92.03 & 98.91
& 97.10 & 99.28
& 83.51 & 85.01
& 85.18 & 84.83 \\

\bottomrule
\end{tabular}

\vspace{-4mm}

\end{table}

\subsection{Further Analysis}

\begin{figure}[t]
    \centering
    \begin{subfigure}[t]{0.48\linewidth}
        \centering
        \includegraphics[width=\linewidth]{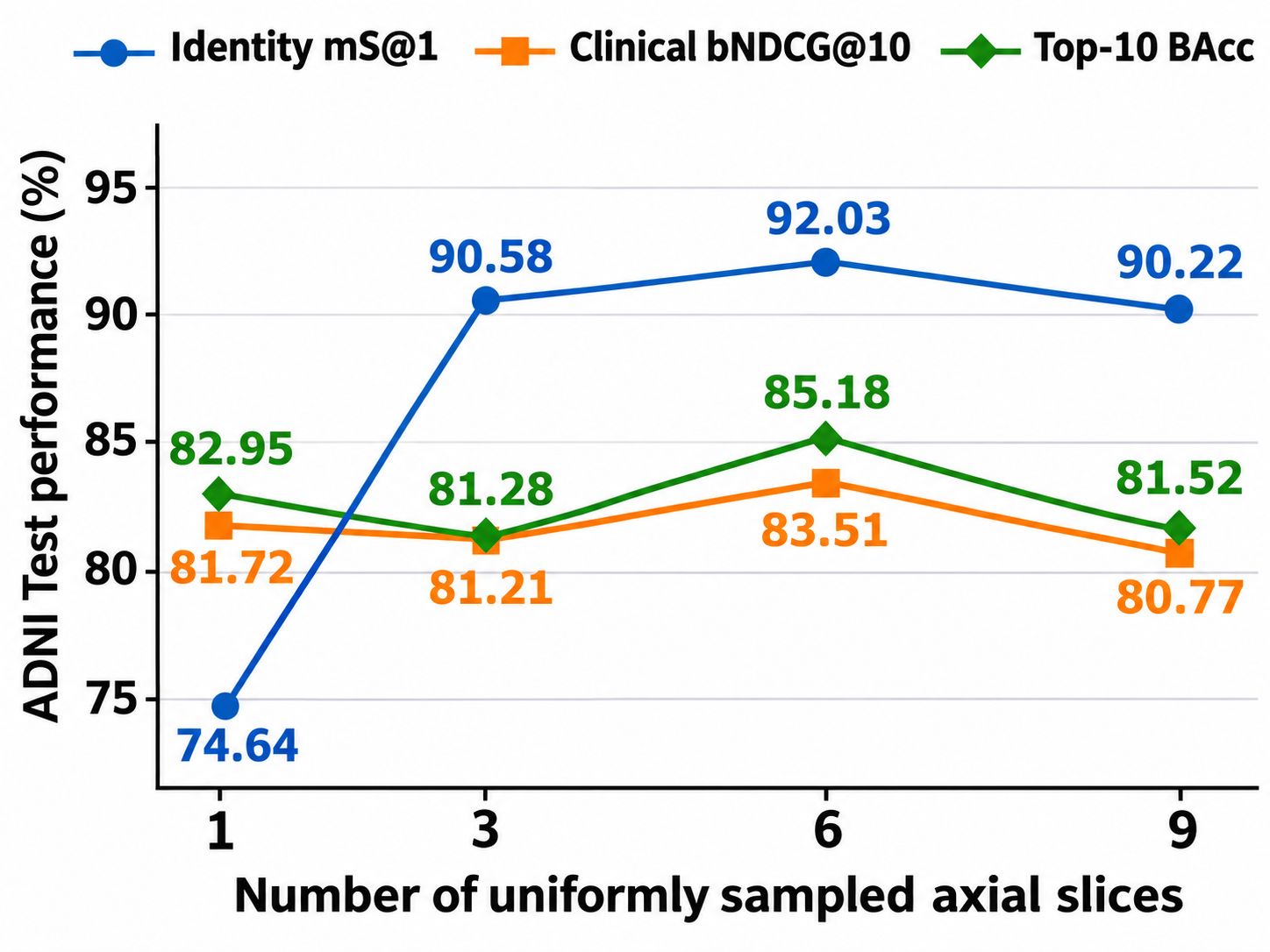}
        \label{fig:slice_number}
    \end{subfigure}
    \hfill
    \begin{subfigure}[t]{0.48\linewidth}
        \centering
        \includegraphics[width=\linewidth]{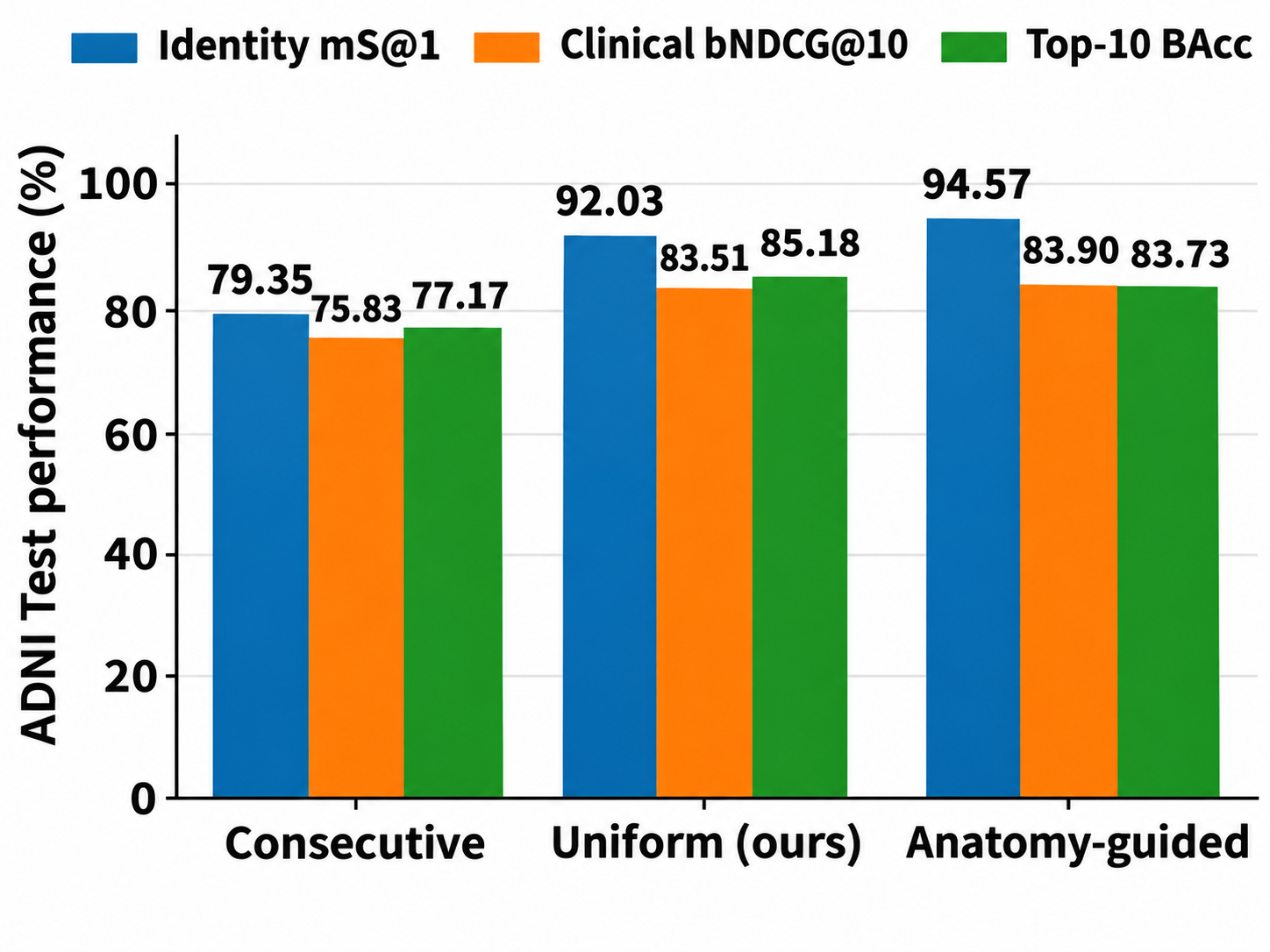}
        \label{fig:slice_position}
    \end{subfigure}
    \vspace{-7mm}
    \caption{
    Impact of the number of input slices (left) and six-slice sampling strategies on retrieval performance (right).
    }
    \label{fig:slice_ablation}
    \vspace{-4mm}
\end{figure}

\noindent\textbf{Impact of Slice Number and Sampling Strategy.}
Previous brain MRI studies have employed six slices for Alzheimer's disease classification~\cite{Fay2023ShortcutLearning}, MRI denoising~\cite{Wang2026SevenTDenoising}, and image-quality assessment~\cite{Kojima2025SNR}. However, the suitability of this configuration for cross-dimensional retrieval remains unclear. We therefore investigate the effects of slice number and sampling strategy on 2D-to-3D retrieval, as shown in Fig.~\ref{fig:slice_ablation}. 
Increasing the number of uniformly sampled axial slices from one to six improves identity mS@1 from 74.64\% to 92.03\%, with six slices also achieving the highest disease-relevant bNDCG@10 and Top-10 BAcc among the evaluated configurations. Increasing the number of slices to nine fails to yield further improvements despite the additional computational cost. With six slices, uniform sampling achieves competitive identity and disease-relevant retrieval performance compared with anatomy-guided sampling, with slightly higher Top-10 BAcc. More importantly, uniform sampling avoids reliance on additional anatomical information for slice selection, offering greater practicality for sparse 2D queries. We therefore adopt six uniformly distributed slices to balance retrieval performance and practical applicability.

\noindent\textbf{Anatomical Localization Consistency.}
To evaluate anatomical localization in the 2D branch, we compare the predictions of the 2D anatomical locator with SynthSeg-derived reference labels. Specifically, the segmentation labels are mapped onto the six slices and converted into patch-level anatomical occupancy distributions. On patches dominated by anatomical regions, we evaluate the predicted distributions using mean absolute error (MAE) and the dominant anatomical labels using Top-1 accuracy.

As reported in Table~\ref{tab:anatomical_consistency}, the locator achieves Top-1 accuracies of 91.06\% and 90.75\% on ADNI and OASIS-3, respectively, with corresponding MAE values of 0.0159 and 0.0158. These consistent results across datasets support the reliability of the predicted anatomical information used for subsequent region interactions in ARI.

\begin{table}[!htbp]
    \centering
    \caption{Anatomical localization consistency on patches dominated by anatomical regions.}
    \label{tab:anatomical_consistency}
    \vspace{-2mm}
    \setlength{\tabcolsep}{6pt}
    \renewcommand{\arraystretch}{0.8}
    \small
    \begin{tabular}{lcc}
        \toprule
        \textbf{Dataset} & \textbf{MAE $\downarrow$} & \textbf{Top-1 Acc. $\uparrow$} \\
        \midrule
        ADNI    & 0.0159 & 91.06\% \\
        OASIS-3 & 0.0158 & 90.75\% \\
        \bottomrule
    \end{tabular}
\vspace{-4mm}
\end{table}
\section{Conclusion}
\label{sec:conclusion}


In this work, we introduced UniAnat, a unified anatomy-aware framework for 2D-to-3D and 3D-to-3D brain MRI retrieval, supporting both subject re-identification and disease-relevant retrieval. Using brain anatomy as a shared reference, UniAnat combines multi-scale spatial encoding and Anatomical Region Interaction (ARI) to construct unified representations, jointly optimized with identity and diagnosis supervision. Anatomy-Guided Clinical Similarity (AGCS) further refines disease-relevant ranking while preserving identity matching. Extensive experiments on four brain MRI datasets demonstrate the effectiveness of UniAnat across retrieval settings and its cross-dataset generalizability. Future work will explore integrating UniAnat into retrieval-augmented generation for medical vision-language models in neuroimaging, where relevant brain MRI cases can provide clinical evidence for image interpretation and reasoning.

\section*{LLM Usage Statement}

We used ChatGPT to assist with literature search, result analysis, and manuscript proofreading and polishing. OpenAI Codex was used to assist with code implementation and debugging. Generative AI tools were also used to assist in creating figure visualizations. All AI-assisted materials were reviewed and revised by the authors, who take full responsibility for the methodology, experimental results, scientific claims, and final content of this paper.

{
    \small
    \bibliographystyle{ieeenat_fullname}
    \bibliography{main}
}


\end{document}